# Routing by Block Summaries Can Miss High-Scoring Keys in Compressed Sparse Attention

Jin Kang
*School of Electrical and Electronic Engineering*
*Nanyang Technological University*
Singapore
kjin6@outlook.com

Lin Tian
*School of Electrical and Electronic Engineering*
*Nanyang Technological University*
Singapore
lin027@e.ntu.edu.sg

***Abstract*—A compressed block can rank below a router’s cutoff even when it contains a key that the query needs. We isolate this effect by varying the grid used to build stored summaries independently of the grid used to select raw tokens. At a fixed summary-grid origin, changing the routing grid changes final-word predictions on 24.46% of natural documents on average. We then test Axis16, which scores retained keys on 16 query-selected coordinates and reranks 32 candidates for 16 attention links. Across three fixed Qwen3-0.6B checkpoints and 512 retrieval examples at 8K context, worst-phase accuracy reaches 98.57%, compared with 95.51% for the original block router and 93.62% for a control that admits every closed block overlapping the 48 nonlocal raw positions. The gain after boundary repair is 4.95 percentage points. With the same weights, stored history and final link budget, how the router discovers candidates determines which retained evidence the model can use. The materials for this paper are available at GitHub.**

## I. INTRODUCTION

The effectiveness of the Transformer attention mechanism has been demonstrated extensively. However, its $O(n^2)$ time complexity, particularly in long-context scenario, necessitates trade-offs among access to historical information, storage requirements, and computational overhead [1]. To mitigate the costs associated with long contexts, compressed sparse attention has emerged as an approach that incorporates sequence compression into sparse attention [2]. For raw-token routing, the two tasks are compressing and representing historical information and selecting retained tokens relevant to the current query [3]. Although these tasks can share the same sequence partitioning scheme, their objectives differ. A summary optimized for efficient storage may not reliably identify which original keys are worth establishing sparse attention connections to. Therefore, compressed representations of historical information and candidate selection over original tokens should be treated as two related but distinct problems.

This distinction is particularly important in long-context settings. The attention mechanism of DeepSeek-V4 combines compressed sparse attention (CSA) and heavily compressed attention (HCA) to balance compressed historical representations, sparse access to original tokens, and computational efficiency. While CSA selects compressed key/value (KV) entries and accesses recent uncompressed tokens through a sliding window, Native Sparse Attention uses compression scores to select blocks of original tokens [2], [3]. In this context, a recent study showed that blockwise KV-cache compression exhibits substantially different retrieval difficulty across alignment phases [4]. These periodic weaknesses motivate us to investigate retrieval performance under different source alignments. Can retrieval failures still occur even when the relevant original keys have been retained?

This work focuses on candidate routing under compression-based alignment. During selection, a coarse-grained selector first ranks compressed blocks, expands the highest-ranked blocks into their corresponding original positions, and then ranks the resulting token candidates. If a key is excluded during coarse-grained selection, it cannot be recovered by subsequent fine-grained scoring, regardless of its accuracy. The Refine reference implementation examined in this work admits closed blocks ending within the nonlocal raw window. It renders some retained original positions structurally inaccessible depending on the alignment phase. Beyond such geometric exclusion, compression-based coarse-grained ranking may also overlook useful candidates at other positions within the original window. We tests this case using D63. When the value is processed, its key lies 63 positions back and its block is eligible at every source phase.

To address this failure mechanism, we propose a repair strategy that decouples candidate discovery from the persistent compression grid. Specifically, Axis16 scores retained original keys using 16 query-selected coordinates to construct a 32-key candidate shortlist and applies the original full-score reranking procedure for final selection. This coordinate-based operation is conceptually similar to the selective fetching mechanism in SparQ Attention [5]. Our contribution lies in diagnosing the routing failures caused by reusing the compression grid and evaluating whether breaking this coupling can mitigate these failures. To isolate the effects of routing, we keep model weights, compression rules, original window ranges, and final attention-link budgets fixed within each router comparison.

Our contributions are threefold. First, we characterize the dependence of candidate exclusion on grid alignment by independently varying the summary grid and the routing grid. Second, we introduce a candidate-discovery repair while explicitly accounting for candidate-set size, attention-link costs, and execution overhead. Third, we conduct paired evaluations on retrieval tasks, longer contexts, and disjoint natural-text documents, incorporating controls for candidate count, uniform coverage, and eligibility-only modifications. On 512 retrieval examples at 8K context, Axis16 raises worst-source-phase accuracy by 4.95 percentage points over the boundary-repaired router across three fixed checkpoints. On natural text, broadening eligibility itself improves correctness across grid origins.

## II. RELATED WORK

Prior work relevant to our study can be broadly categorized into four areas: phase sensitivity in compressed representations, block-level routing, selective fetching, and storage and execution optimization.

**Compression and Phase Sensitivity:** Zhu et al. revealed the sensitivity of blockwise KV-cache compression to window alignment and investigated the specialization of attention components [4]. Building on these findings, our work further decouples summary generation from candidate routing and independently varies their respective grids to distinguish information loss caused by lossy storage from access failures caused by candidate exclusion.

**Block-Level Routing:** Block-level routing determines which compressed blocks and their corresponding original tokens are admitted to subsequent attention computation. Native Sparse Attention employs coarse-grained compressed selection to guide fine-grained token selection [3]. MoBA selects KV blocks based on query scores against mean-pooled keys, while SeerAttention learns block-level gating over pooled queries and keys through self-distillation [6], [7]. PISA progressively narrows the candidate space using LogSumExp-based top-k routing [8]. These approaches highlight the importance of coarse-grained selection in long-context sparse attention. Our work further investigates the phase dependence that may arise when candidate discovery reuses the compression grid and explores how to mitigate the resulting candidate exclusion.

**Selective Fetching:** Another line of research focuses on retrieving cached historical information at lower cost to refine the candidate set. SparQ leverages query-coordinate information to selectively fetch cached history [5]. Quest estimates query-dependent page importance using the minimum and maximum values of keys, while FASA estimates token importance through dominant-frequency partitioning [9], [10]. Inspired by these selective fetching strategies, we focus specifically on diagnosing and repairing candidate-routing failures caused by compression-grid reuse.

**Storage and Execution Optimization:** Storage and execution efficiency are also critical for long-context inference. FlashAttention reduces memory communication in exact attention through blockwise tiling, while Grouped-Query Attention (GQA) shares KV heads across multiple query heads [11], [12]. In our study, we maintain identical persistent storage requirements and final attention-link budgets across methods, while separately measuring the additional overhead introduced by candidate routing.

## III. COMPRESSION-ALIGNED CANDIDATE FAILURES

### *A. Setting and Interventions*

Each layer stores one compressed KV summary per closed eight-token block and retains 64 raw positions, including the current token. The most recent 16 positions form the local window. From the other 48 positions, at distances 16 through 63, each KV group can select up to 16 additional raw links. The attention operation also sees all closed summaries. Block width and stride are both eight, with origin equal to the layer index modulo eight, ensuring that the compression grids are not fully aligned across layers.

The baseline, Refine, selects four eligible compressed blocks and expands up to 32 raw candidates before full-dimensional refinement chooses up to 16 links. Eligibility requires the compressed block’s ending position to lie inside the extra raw interval. The oldest expanded block can be partially outside the raw horizon, reducing its valid candidate count. Short histories likewise use only the available causal tokens.

Based on this design, we define three perturbations. Source phase moves a record’s key to a different residue modulo eight while preserving its identity and answer. Grid shift changes the compression origin while keeping input tokens and position IDs fixed. Prefix insertion adds 16–23 natural tokens before an unchanged body, shifting positions and changing prefix content. Throughout, phase refers to alignment with a block grid.

### *B. Structural Exclusion Before Ranking*

For a query at position $t$, let the extra raw interval be $[a, b] = [t - 63, t - 16]$. Under grid origin $\delta$, eligible block endings satisfy $e \equiv \delta - 1 \pmod 8$ and $a \leq e \leq b$. Define

$$r = (b - \delta + 1) \bmod 8. \tag{1}$$

**Proposition 1 (phase-dependent exclusion).** For a full 48-key extra interval, the union of all eligible block supports ends at $b - r$. Consequently, the retained keys at $b - r + 1$ through $b$ cannot enter the baseline candidate set, regardless of their full query-key scores.

The largest eligible block ending is $b - r$. Every other eligible ending differs by a multiple of eight, and its width-eight support lies no farther to the right. All supports therefore exclude the last $r$ positions. The interval contains six eligible endings; their consecutive supports cover every position from $a$ through $b - r$ after clipping. Hence the excluded count is exactly $r$, which ranges from zero to seven as the grid origin changes.

Fig. 1 shows the excluded positions at the recent edge of the extra interval. The D63 key lies at the opposite edge, at distance 63 when its value is processed. Its block can enter the coarse ranking at every phase, whether that block survives the top-four cutoff is a separate question.

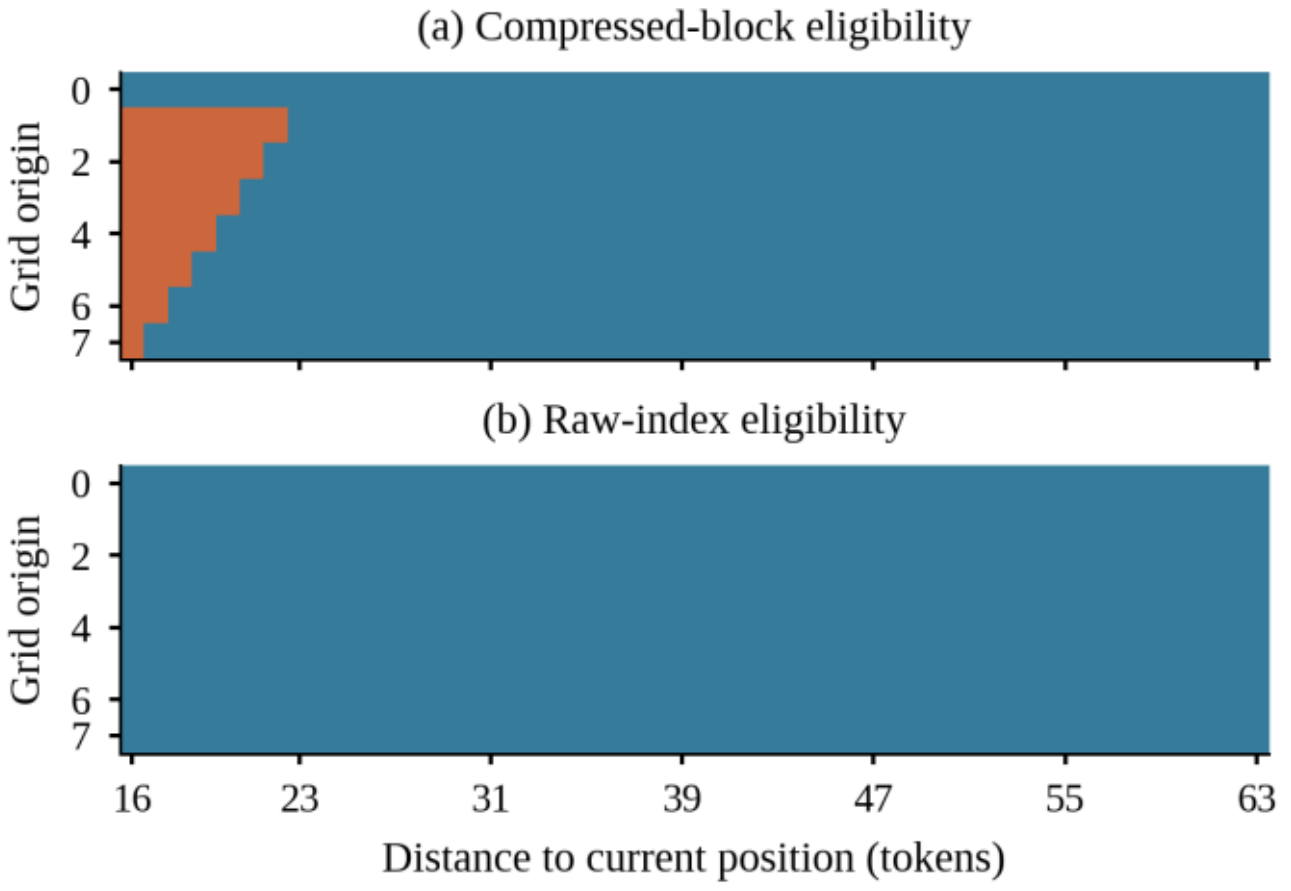

Fig. 1. Structural eligibility of retained extra raw keys for query position 127. Blue cells can enter some eligible compressed block; orange cells are excluded before coarse ranking. Raw-token discovery can score all retained keys at every compression origin.

## *C. Candidate Quantity Is Not Candidate Quality*

A selector can cover the target’s distance and still miss keys that matter to the model. At fixed incoming states, we measured the fraction of Fullscan’s top 16 keys present in each shortlist. Switching from Refine to raw-coordinate discovery raised this recall from 79.56% to 95.79% on checkpoint L and from 75.38% to 94.62% on S57. The task-level comparisons in Section VI test whether that change carries through to the answer.

# IV. Routing Independently of the Compression Grid

## *A. Raw Coordinate Index and Refinement*

Let $q$ denote the average query vector within a GQA group, after normalization and positional rotation. Let $I$ contain the 16 coordinates with largest $|q_j|$. For every available extra raw key $k_i$, the index computes

$$\hat{s}_i = q_I^T k_{i,I}. \tag{2}$$

For each KV group, Axis16 maintains a single shortlist of up to 32 keys, which the group’s two query heads score in full dimension; the scores are averaged across the two heads to select a shared top 16, to which both heads then attend with their own attention weights, alongside the local window and stored summaries. Fullscan uses the same group score on all 48 keys, whereas native dense attention attends over the full causal history. Neither variant introduces trainable parameters or a persistent KV copy.

At a given layer, fixed incoming queries and raw keys give Axis16 the same shortlist for every compression origin. The rest of the network still responds to the summary grid, and the selected links can change hidden states at subsequent layers.

Boundary first admits every causally closed block that intersects the extra raw interval, while otherwise retaining Refill's compressed-block ranking and deterministic filling of available candidate slots. The two comparisons thus disentangle these changes: Boundary versus Refill isolates eligibility, whereas Axis16 versus Boundary tests whether raw-key discovery adds value beyond that change. All three routers still attend to compressed summaries.

## *B. When the Shortlist Contains Fullscan’s Top Keys*

For a shared key, averaging the two head-wise dot products equals taking the dot product with the group-mean query in (2), in exact arithmetic. We omit the common positive attention scale from both rankings. Let full scores be $s_i = q^T k_i$, sorted in descending order, and let $\varepsilon = \max_i |s_i - \hat{s}_i|$. For a full 48-key interval, a sufficient condition for the projected top-32 set to contain all true top-16 keys is

$$s_{(16)} - s_{(33)} > 2\varepsilon. \tag{3}$$

Under (3), each true top-16 key has a larger projected score than every key ranked 33rd or below by the full score. Since at most 31 other keys can outrank it, the key is guaranteed a place in the shortlist; whenever the full scores also separate ranks 16 and 17, reranking then recovers Fullscan’s set exactly. Cauchy–Schwarz bounds $\varepsilon$ by the omitted-query norm times the largest omitted-key norm, and choosing the largest-magnitude query coordinates minimizes the former.

## *C. Controls and Resource Accounting*

Table I separates candidate generation from full raw probes. Refill preserves Refine’s candidates and deterministically fills missing slots. Uniform32 uses 32 fixed distances spread across the extra interval. Relative4 constructs twelve query-relative four-token raw-key means, selects eight groups, and refines their 32 keys. Its groups are independent of the persistent compression grid, but centroid construction reads all 48 raw keys in full dimension.

TABLE I
Candidate Discovery and Final Connectivity

| Router | Candidate generation | Full raw probes | Extra links |
| --- | --- | --- | --- |
| Refine | Top 4 eligible blocks | ≤32 | ≤16 |
| Refill | Refine plus slot filling | ≤32 | ≤16 |
| Boundary | Overlapping blocks plus refill | ≤32 | ≤16 |
| Uniform32 | Fixed relative distances | ≤32 | ≤16 |
| Relative4 | Twelve raw centroids | ≤32* | ≤16 |
| Axis16 | 48 scores in 16 coordinates | ≤32 | ≤16 |
| Fullscan | All extra raw keys | ≤48 | ≤16 |

*Relative4 also reads all 48 raw keys to form its centroids. All seven methods use the same persistent KV cache. Short histories can supply fewer candidates.

Per KV group, Axis16 first scores 48 keys on 16 coordinates and then has each query head score up to 32 keys in full dimension, whereas Fullscan scores up to 48 keys in full dimension directly. Beyond these scoring passes, the routing cost also includes gathering coordinates and sorting candidates. The 64-position raw cache remains fixed in size, while the number of compressed summaries grows with context.

# V. Experimental Design

## *A. Checkpoints and Fixed Comparisons*

We use three adapted checkpoints, E, L, S57, and all three start from the same pretrained Qwen3-0.6B model. It has 28 layers, hidden size 1,024, 16 query heads, eight KV heads and head dimension 128 [13]. We adapt the backbone directly using labeled retrieval examples and next-token prediction on FineWeb-Edu. E denotes the seed-54 branch from the initial gate study. L denotes the seed-55 branch from the learning-schedule study. S57 repeats L’s initial recipe with seed 57. The first 1,200 updates use 16 records per sequence, key–value distances of 1, 3, 7 or 15, and a cosine learning-rate schedule with peak $10^{-4}$. Training uses the gold targets throughout.

Each K and V pooling gate scores token content. A centered scale correction and bias adjust that score for each offset in the eight-token block, and E learns these adjustments in the initial stage, then resets them to zero. L and S57 fix them at zero from initialization. All branches keep them frozen for three further 1,200-step stages. The first uses compressed summaries plus a 64-token local window at learning rate $2 \times 10^{-5}$, and the next two use Refine at $5 \times 10^{-6}$ with the same summaries. These stages add distances 23 and 27. Their seeds are 71/81/91 for E, 72/82/92 for L and 73/83/93 for S57.

Every stage uses four 1,024-token retrieval sequences per update and adds one 1,024-token natural sequence every fourth update with loss weight one. AdamW restarts at each stage with $\beta_1 = 0.9$, $\beta_2 = 0.95$, weight decay 0.1 and gradient clipping at 1. The three continuation stages warm up for 100 steps and then hold the learning rate constant. We use each branch’s final weights for all its router comparisons. Axis16 is fixed before confirmation and requires no router-specific training.

E was already near ceiling in the development screen, where Axis16 and Fullscan both reached 98.44% worst-phase accuracy. The natural-text pilot focused on L and S57, which showed greater separation between routers, and its follow-ups retained that pair. The initial length extension likewise used the two branches whose confirmation runs had finished while E’s run was still in progress. The expanded 8K evaluation and the natural-text reevaluation, in contrast, include all three branches.

## *B. Synthetic Retrieval and Length Extension*

Each synthetic prompt contains 16 KV records. In the D63 setting, a record’s value occurs 63 token positions after its key; a further 128 filler tokens precede the final query, so that at that point every record value falls outside the 64-token raw window. The gold answer is scored against the full vocabulary. The original 2K confirmation uses 512 logical examples with eight source phases and 256 with eight prefix variants, while additional panels either cross source phase with grid shift or check shorter distances.

Fig. 2 gives an actual generated example with zero-based positions. At the value position 903, the key at 840 is retained at a distance of 63 tokens from the current position and can compete for an extra raw link. At the final input position 2047, the raw horizon is instead [1984, 2047], so the value at 903 is no longer directly accessible. The inserted gap is exactly [1912, 2039]; it is separate from the KV distance and need not immediately follow the target value. The final input predicts the answer token at position 2048.

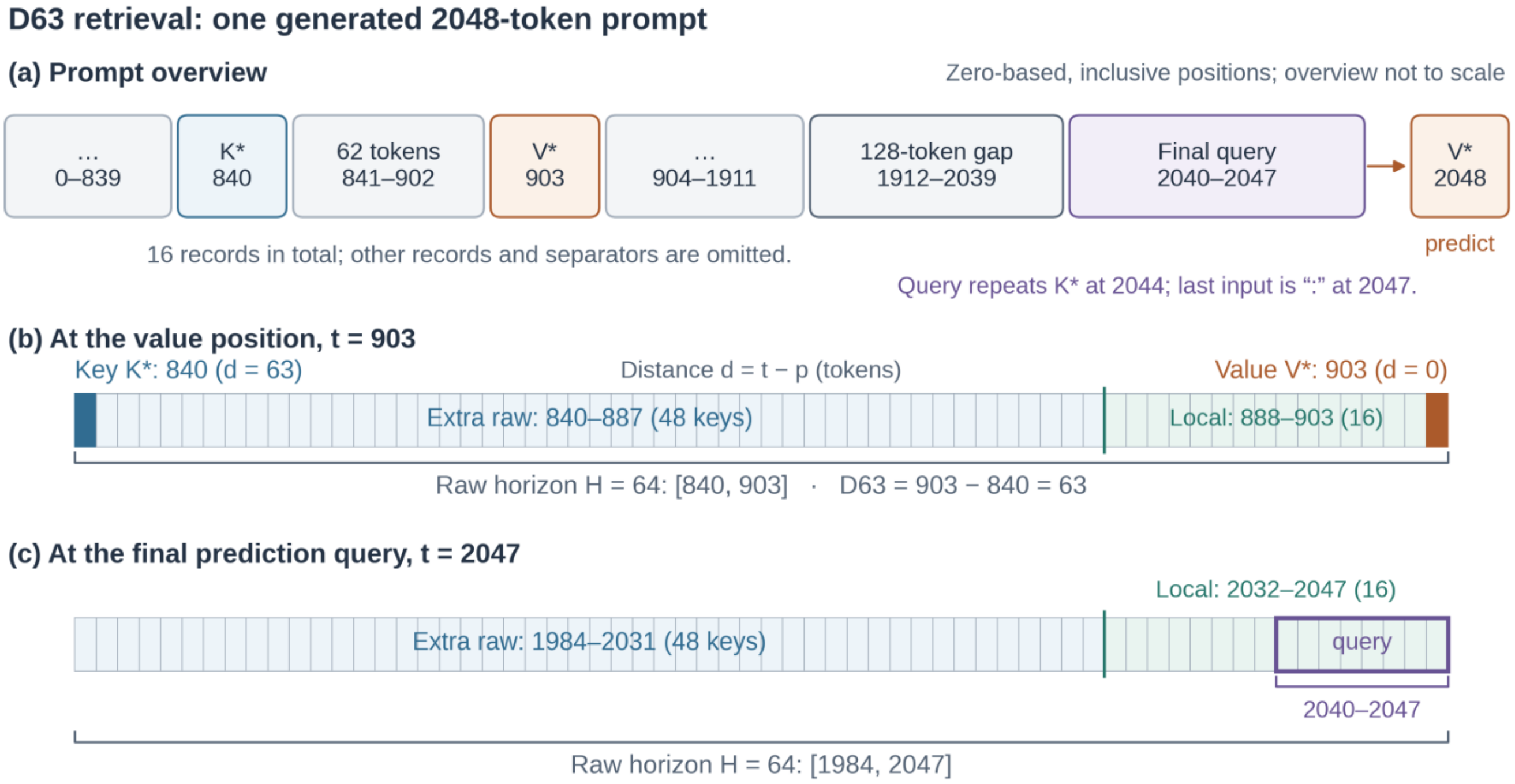

Fig. 2. A D63 sample and two attention-query positions. K* and V* label actual single-token key/value identities in AD logical example 0, source phase 0 (seed 514717); the prompt has 16 records. The overview omits other records and is not to scale. Both window zooms show 64 equal-width token slots: 48 extra raw positions (blue) and 16 local positions (green), including the current token. The purple outline marks the final eight-token query suffix, which repeats K* at position 2044. D63 means 63 index steps, with 62 intervening tokens; the final query cannot directly retrieve V* from the raw window.

The first length study tested L and S57 on 128 examples per length at 2K, 4K and 8K, whereas the expanded study draws a fresh sample of 512 D63 examples at 8K, plus a separate 128-example anchor at 2K. Each example has eight source phases and is shared by E, L and S57 and all four routers. With the raw horizon fixed at 64 throughout, longer contexts increase the total history through which the model must carry the association.

## *C. Natural Documents and Crossed-Grid Intervention*

We use teacher-forced final-word prediction on the OpenAI version of LAMBADA [14]. After a 256-document pilot, we drew 1,024 documents for transfer and three disjoint sets of 512 for the crossed-grid, candidate-count and boundary studies. Each new draw excluded earlier evaluation and profiling documents and duplicate texts. The three-checkpoint reevaluation uses the same 512 boundary-study documents. Across the four evaluated cohorts, unprefixed passages contain 51–158 tokens and the target words span one to five subtokens.

All comparisons use the same target length and causal positions. A word is correct when every greedy subtoken prediction matches the gold subtoken, and its negative log-likelihood (NLL) sums the losses over those subtokens. The eight grid shifts keep a document and its position IDs fixed, while the eight prefix variants prepend 16–23 tokens from a natural-text stream.

The mechanism study independently varies the summary grid $m$ and candidate-routing grid $r$. At a layer, both pooling operations receive the same incoming hidden states and raw keys. Summaries from $m$ enter attention; temporary compressed keys from $r$ serve only coarse candidate discovery. Each checkpoint has 64 Refine grid pairs, plus eight summary-grid settings each for Axis16 and Fullscan, for 160 evaluated cells. The diagonal $m = r$ exactly reproduces the original baseline. Changing routing at fixed $m$ can still change downstream states; it does not freeze every summary tensor across the whole network.

### D. Metrics, Statistical Units, and Verification

For each checkpoint, we report three statistics: worst-phase accuracy, the lowest of eight phase-specific accuracies across examples; all-grid correctness, which counts a document once if its final word is correct at every grid origin; and mean accuracy, which averages correctness over all documents and origins. Each statistic is computed within each fixed checkpoint and then averaged across checkpoints.

In each confirmatory quality study, the two prespecified primary contrasts receive paired 97.5% confidence intervals (CIs), targeting 95% familywise coverage by Bonferroni adjustment. Resampling operates on logical examples or documents, carrying all phases, routers and checkpoints together, with 10,000 bootstrap draws for the expanded 8K contrasts (Axis16 versus Refine and versus Boundary on worst-source-phase accuracy) and for the original boundary study's retrieval and all-grid endpoints, and 5,000 for the transfer and crossed-grid studies. The three-checkpoint natural reevaluation and checkpoint-specific intervals are descriptive (95%); table and figure notes identify secondary endpoints.

The eight diagonal settings of the crossed-grid experiment and four negative controls per checkpoint reproduce the reference logits exactly on GPU. Evaluation batches are set by independent profile inputs before scoring, with natural-text quality using batch one. The native full-attention reference retains every causal KV position in all 28 layers and shares E's 4,800-step and forward-token budgets, including identical input hashes on all 3,600 continuation updates, although the sparse and dense operators have different arithmetic costs.

## VI. RESULTS

We first test whether raw-key discovery improves worst-phase retrieval after boundary eligibility is repaired. We then test the result across source positions, prefix insertions and context lengths, and calibrate it against a native full-attention model. On natural documents we measure final-word accuracy, correctness across all eight grids and word loss. The crossed-grid intervention identifies the contribution of routing, and the final benchmark measures decoding cost.

### A. Block Ranking Misses Eligible Keys at 8K

Axis16 reaches 98.57% worst-source-phase accuracy on 512 new D63 examples at 8K context (Table II). Its gain is 3.06 percentage points (pp) over Refine, with a paired 97.5% CI of [2.08, 4.10], and 4.95 pp over Boundary [3.84, 6.32]. Fullscan reaches 98.63% with the same 16 final links. The comparison holds the weights, raw horizon and stored summaries fixed.

TABLE II
WORST-SOURCE-PHASE RETRIEVAL ACCURACY AT 8K (%)

| Checkpoint | Refine | Boundary | Axis16 | Fullscan |
| --- | --- | --- | --- | --- |
| E | 99.61 | 99.61 | 99.61 | 99.61 |
| L | 92.38 | 93.75 | 96.88 | 96.88 |
| S57 | 94.53 | 87.50 | 99.22 | 99.41 |
| **Mean** | **95.51** | **93.62** | **98.57** | **98.63** |

512 logical examples, each evaluated at all eight source phases. The final row averages the three checkpoint-specific minima.

All four routers reach 99.61% on E, while Axis16 outperforms Refine on both L and S57. Its gain over Boundary is 3.13 percentage points on L and rises to 11.72 points on S57. On S57, Boundary allows additional blocks to compete for the top four slots and scores 87.50%, while Axis16 reaches 99.22%, placing it 4.69 percentage points above Refine. By scoring individual keys, Axis16 can admit a relevant key to the shortlist even when its block summary ranks below the cutoff.

### B. Source Alignment, Prefix Insertion and Context Length

On the independent 2K confirmation set, Axis16 improves both prespecified endpoints over Refine (Table III). The gain in worst accuracy is 2.15 pp across source phases and 3.39 pp across real prefix insertions. Fig. 3 shows the individual checkpoint differences and their paired aggregate.

TABLE III
PAIRED RETRIEVAL CONTRASTS ACROSS LENGTHS AND PERTURBATIONS

| Panel | Refine worst (%) | Axis16 worst (%) | Gain (pp), 97.5% CI |
| --- | --- | --- | --- |
| 2K source | 96.680 | 98.828 | 2.148 [1.367, 3.060] |
| 2K prefix | 95.703 | 99.089 | 3.385 [2.083, 4.948] |
| 4K source | 93.750 | 97.656 | 3.906 [1.953, 7.031] |
| 8K source | 91.016 | 96.875 | 5.859 [2.344, 9.766] |

The 2K confirmation averages E, L and S57. The 4K and 8K rows use a separate length study with L and S57 and 128 examples per length. Each interval compares Axis16 with Refine.

Mean source accuracy also rises from 98.06% to 99.35%, and mean prefix accuracy from 97.62% to 99.25%. The source-phase accuracy gap falls from 2.54 to 0.85 pp. Both methods score 100% at their worst phase on the D31, D47 and D55 guard panels for all three checkpoints.

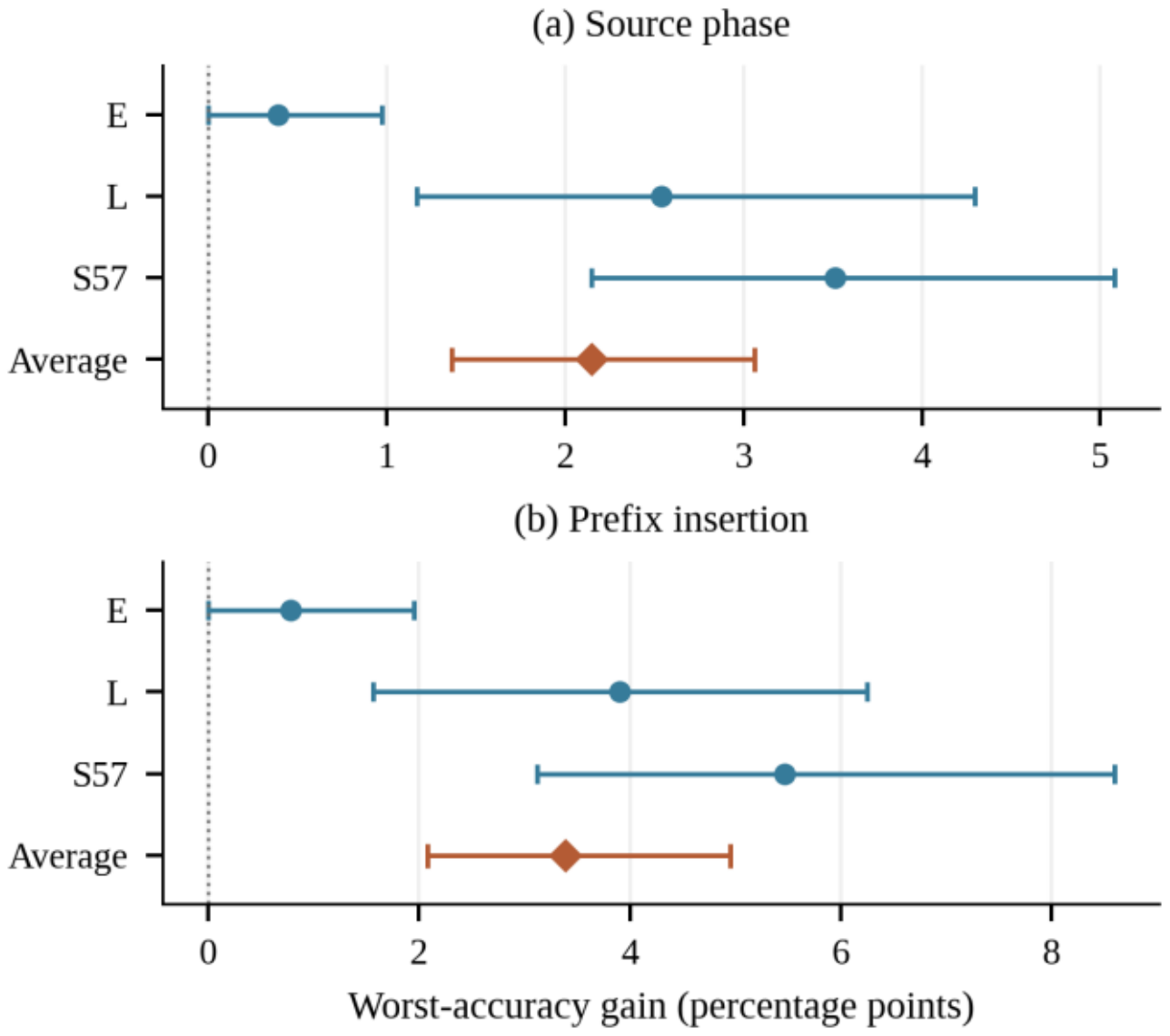

Fig. 3. Independent paired retrieval confirmation. Dots show E, L, and S57 checkpoint contrasts with 95% intervals; diamonds show the prespecified three-block average with 97.5% intervals. All intervals resample complete logical examples and preserve cross-checkpoint pairing.

The original length study found gains of 3.91 pp at 4K and 5.86 pp at 8K (Table III). In the separate 2K anchor drawn with the expanded study, worst-source accuracy averages 93.75% for Refine, 91.15% for Boundary, 97.40% for Axis16 and 97.66% for Fullscan. Each estimate uses its own study’s sample.

## *C. Full Attention and Key–Value Distance*

The native dense model reaches 1.56% and 1.37% worst-phase D63 accuracy at 2K and 8K after 4,800 updates. At 1,200 updates the corresponding scores were 0.00% and 0.20%. A separate diagnostic varied the KV separation while fixing record keys, query and answer on 32 fresh examples per condition. At 2K, the final dense model’s mean accuracy was 100% at D7, D27 and D31, 89.45% at D47, and 2.34% at D63. Removing the additional 128-token query gap gave 0.39% at D63. Because the matched curriculum covers distances up to D27, the dense model’s D63 score measures how well it extrapolates beyond its training range. The maximum retrieval accuracy attainable with dense attention at D63 remains undetermined.

## *D. Natural Narrative Transfer*

On 1,024 disjoint documents, Axis16 raises worst-prefix accuracy over Refine by 0.93 pp (97.5% CI [0.05, 2.15]). For the other primary endpoint, worst-grid accuracy, the difference is 0.44 pp [−0.49, 1.56]. These endpoints describe the worst aggregate accuracy over eight variants.

At the document level, more final words are correct under every perturbation (Table IV). The gains in all-eight correctness are 2.78 pp for grids and 3.13 pp for prefixes, with prespecified secondary intervals of [1.66, 3.91] and [1.90, 4.40] pp at 97.5%.

TABLE IV
NATURAL TRANSFER ON 1,024 DISJOINT DOCUMENTS

| Perturbation | Router | All 8 correct (%) | Prediction changes (%) | Word NLL |
|---|---|---|---|---|
| Grid | Refine | 18.945 | 41.553 | 4.65708 |
| Grid | Axis16 | 21.729 | 32.568 | 4.59220 |
| Prefix | Refine | 20.459 | 36.621 | 4.26303 |
| Prefix | Axis16 | 23.584 | 25.049 | 4.19487 |

Values average L/S57. All-variant correctness and NLL are secondary to the prespecified worst-accuracy endpoints. Prediction consistency alone can include consistently wrong answers.

For grid shifts, the proportion of documents whose predicted word changes falls from 41.55% to 32.57%. For prefix insertion, it falls from 36.62% to 25.05%. Table IV shows both stability and correctness because a model can give the same wrong answer under every shift.

## *E. Independently Manipulating the Two Grids*

Changing the routing grid while holding the summary-grid origin fixed changes at least one target-word prediction across the eight routing origins for 24.46% of documents on average (descriptive 95% CI [22.25%, 26.73%]). The rates are 22.27% for L and 26.66% for S57, averaged over summary origins. Fig. 4 shows all 64 grid pairs.

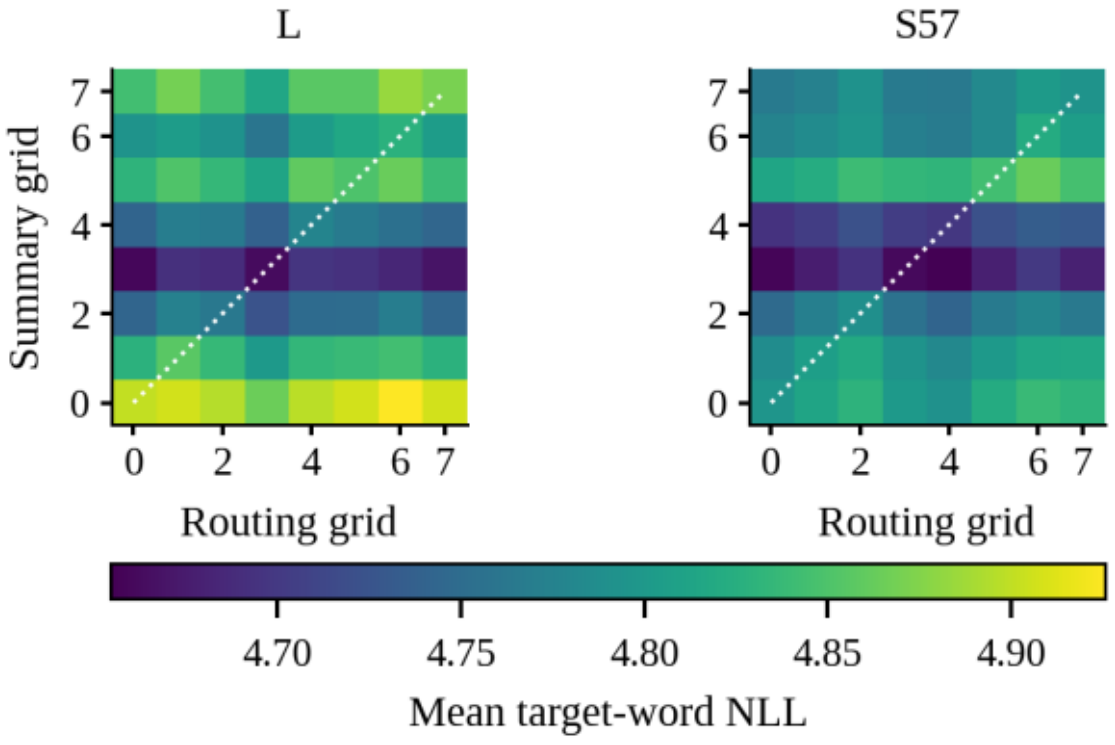

Fig. 4. Crossed summary/routing-grid loss surfaces on 512 new natural documents, using a shared color scale. The dotted diagonal reproduces the original coupled-grid baseline. Off-diagonal conditions change routing and summary origins independently; later hidden states remain free to respond.

For each document’s word loss, write

$$Y(m, r) = \mu + A(m) + B(r) + I(m, r), \tag{4}$$

where A and B are centered marginal means and I is the doubly centered interaction. Under equal weighting of the 64 cells, the summary grid accounts for 61.80% of the mean within-document loss variance, the routing grid for 33.32%, and their interaction for 4.88%. These percentages refer to variation in word loss across the intervention.

On these 512 documents, Axis16 lowers mean within-document loss variance across summary grids from 0.3293 to 0.1898, a 42.35% reduction (paired difference −0.1394, 97.5% CI [−0.1928, −0.0980]). It also raises all-grid correctness from 16.99% to 20.21%, a 3.22 pp gain [1.56, 4.98]. Both endpoints were specified before evaluation.

## *F. Candidate-Count and Content Controls*

Six fixed routers were evaluated on a further 512 documents (Table V). With the same 32-candidate limit, Axis16 raises all-grid correctness over Refill by 1.46 pp (97.5% CI [0.20, 2.83]). Against Uniform32 the estimate is 1.27 pp [−0.49, 3.08]. Fig. 5 shows both primary comparisons.

TABLE V
CANDIDATE CONTROLS ON 512 FURTHER NATURAL DOCUMENTS

| Router | Grid all 8 (%) | Grid NLL | Prefix all 8 (%) | Prefix NLL |
|---|---|---|---|---|
| Refine | 19.727 | 4.66056 | 20.898 | 4.24731 |
| Refill | 21.094 | 4.62178 | 20.996 | 4.21052 |
| Uniform32 | 21.289 | 4.74884 | 20.801 | 4.36247 |
| Relative4 | 22.363 | 4.61377 | 22.461 | 4.19378 |
| **Axis16** | **22.559** | **4.61816** | **22.070** | **4.19750** |
| Fullscan | 22.559 | 4.61609 | 22.559 | 4.19772 |

Two-checkpoint means. Primary comparisons are Axis16 versus Refill/Uniform32 on grid all-variant correctness.

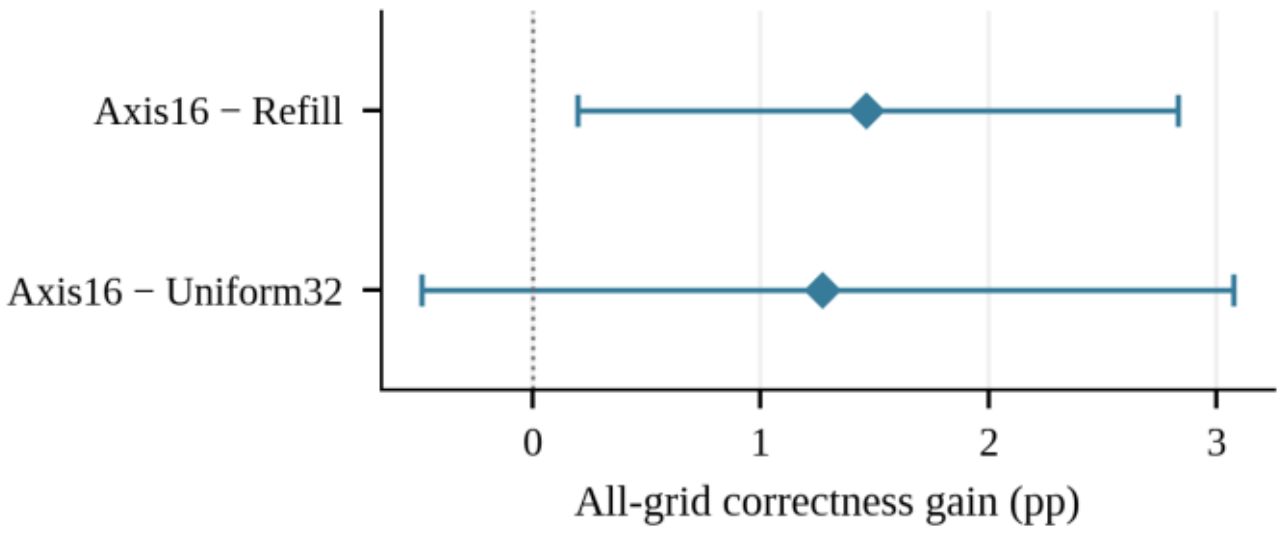

Fig. 5. Paired 97.5% intervals for the two prespecified differences in all-grid correctness on the candidate-control documents.

Relative4 reaches 22.36% all-grid correctness, and Axis16 and Fullscan both reach 22.56%. Their shortlists use different constructions. Relative4 reads all 48 keys to form query-relative centroids, while Axis16 uses selected coordinates before full reranking.

### *G. Boundary Eligibility on Retrieval and Natural Text*

The original boundary study compares Axis16 and Boundary on two fixed checkpoints, L and S57. It prespecified one retrieval endpoint on 512 new D63 examples at 2K and one natural endpoint on a further 512 documents. The latter documents are reused in the three-checkpoint reevaluation in Table VI.

Axis16 raises worst-phase retrieval accuracy by 8.20 pp over Boundary (97.5% CI [6.35, 10.06]). Worst accuracies are 93.07% for Refill, 89.65% for Boundary, and 97.85% for both Axis16 and Fullscan. Axis16 also improves on Refill by 4.79 pp (descriptive 95% CI [3.71, 6.25]). The independent 8K study in Table II shows gains over both Refine and Boundary.

On the natural endpoint, Boundary raises all-grid correctness from 18.46% with Refill to 20.90% (descriptive gain 2.44 pp, 95% CI [1.27, 3.71]). Axis16 further reaches 21.48%. Its prespecified difference from Boundary is 0.59 pp (97.5% CI [−0.59, 1.76]). Thus boundary eligibility accounts for a measurable part of the improvement over Refill on these documents.

Reevaluating the same 512 documents with E, L and S57 gives the three complementary measures in Table VI. Relative to Refine, Axis16 raises all-grid correctness by 3.65 pp (descriptive 95% CI [2.21, 5.14]). Relative to Boundary, the all-grid estimate is +0.65 pp [−0.20, 1.50]. Boundary has the higher mean accuracy and lower word NLL. The signed Axis16-minus-Boundary differences are −0.56 pp [−1.02, −0.11] and +0.0230 [0.0102, 0.0356], respectively.

TABLE VI
FINAL-WORD PREDICTION ON THE BOUNDARY-STUDY DOCUMENTS

| Router | Mean acc. (%) | All 8 (%) | Word NLL |
|---|---|---|---|
| Refine | 26.36 | 17.84 | 4.3959 |
| Boundary | 28.01 | 20.83 | 4.2640 |
| Axis16 | 27.45 | 21.48 | 4.2870 |
| Fullscan | 27.34 | 21.16 | 4.2917 |
| Dense 1,200 | 22.85 | 22.85* | 4.5857 |
| Dense 4,800 | 34.96 | 34.96* | 3.5505 |

Sparse rows average three fixed checkpoints on 512 documents. All 8 requires correct prediction at every grid origin. *Full attention is grid-invariant, so one dense evaluation gives both accuracy entries.

On E, the branch with matched training inputs and budget, mean accuracy is 25.71% for Refine, 26.73% for Axis16 and 34.96% for full attention. The observed gap narrows from 9.25 to 8.23 pp. All-grid correctness is 17.97%, 21.48% and 34.96%, respectively, and the corresponding word NLLs are 4.4078, 4.2832 and 3.5505.

### *H. Incremental Decoding Cost*

We timed all seven routers on one NVIDIA L40S with checkpoint L. Each keeps a 64-position raw KV ring, closed summaries and unfinished pooling state. At 2K and 8K prompt lengths and batch sizes one and eight, we measured 128 greedy decode steps after prefill. Each condition had one warmup and five timed trials with randomized method order. The eager implementation used FP32 weights and routing scores with BF16 autocast.

TABLE VII
INCREMENTAL DECODING AT 8K ON ONE NVIDIA L40S

| Router | B1 ms/token | B8 ms/step | B8 tokens/s |
|---|---|---|---|
| Refine | 55.07 | 67.11 | 119.21 |
| Refill | 68.25 | 85.20 | 93.89 |
| Boundary | 69.70 | 86.36 | 92.64 |
| Uniform32 | 58.50 | 72.21 | 110.79 |
| Relative4 | 62.82 | 77.66 | 103.02 |
| Axis16 | 50.27 | 62.34 | 128.33 |
| **Fullscan** | **43.73** | **53.02** | **150.88** |

Medians of five trials. Batch-eight throughput sums generated tokens over all eight sequences. Prefill is timed separately. All routers use the same cache bytes at a given length and batch size.

At 8K and batch one, Refill adds 13.19 ms/token over Refine. On identical middle-layer query and cache tensors, filling the shortlist increases selector time from 0.518 to 1.019 ms/call. It adds 105 GPU kernels, including 81 for deduplication. Boundary shares this refill path. Axis16 takes 50.27 ms/token and Fullscan 43.73. The separate trace of the 48-key selector shows why Fullscan is faster here. Axis16 launches 65 kernels per call versus 24 for Fullscan. Coordinate selection, indexed reads, coarse scores and shortlist packing account for the 41 additional kernels.

We also timed the standalone selector over 48 to 3,072 nonlocal keys on the RTX PRO 6000, using fixed synthetic BF16 queries and keys, the same head dimensions, 32 shortlisted keys and 16 final links. At batch eight, Axis16 first ran faster at 3,072 keys in eager mode (0.394 versus 0.688 ms per call) and at 1,536 with CUDA Graph replay (0.178 versus 0.249 ms). At batch one, Fullscan was faster in both modes at every tested size. Table VII gives full-model decode times at the trained 64-token horizon.

## VII. DISCUSSION

Under Refine, a retained key receives a sparse link only if its block enters the candidate pool and its individual score is high enough for selection during refinement. Refine’s ending-position rule can also exclude up to seven positions at the recent edge of the retained window. D63 probes the opposite edge. When a value is processed, its key occupies the oldest retained position, where its block is already eligible under Refine. Boundary allows every closed block that overlaps the retained window to compete for a place in the candidate pool. If a block ranks below the cutoff, even a high-scoring raw key in that block is excluded before refinement.

The crossed-grid intervention isolates the effect of routing by varying the routing-grid origin at a fixed summary-grid origin, while the shortlist audit holds the model state fixed to identify which keys each router admits. On L and S57, Axis16’s coordinate-based search recovers more of Fullscan’s top-ranked keys than block-summary routing does. This advantage carries through to 8K retrieval, where Axis16 matches Fullscan’s worst-phase accuracy on L and reaches 99.22% against Fullscan’s 99.41% on S57, using at most 32 full-dimensional probes and the same 16-link budget.

The quality studies use one 0.6B backbone, a 64-token raw horizon and natural passages of 51–158 tokens. On these passages, broadening eligibility itself recovers correct words across grids (Table VI). With 48 extra raw keys, Fullscan gives the fastest measured decoding (Table VII). The larger-window selector experiment shows how the ordering changes with batch size and execution mode. Fused kernels would require their own end-to-end measurements.

The crossed-grid experiment can also be applied to other block routers. Holding the summary origin fixed and varying which blocks nominate keys tests routing sensitivity directly. A comparison with raw-key scoring at the same final link budget then tests whether the excluded candidates matter for retrieval.

## VIII. Conclusion

When a sparse attention layer uses block summaries to build its shortlist, it can overlook a relevant key already in the cache if the block containing that key ranks below the cutoff, even after the boundary rule makes the block eligible. By scoring retained keys directly, Axis16 recovers candidates that block ranking overlooks and improves worst-phase accuracy by 4.95 percentage points over the boundary-repaired router on 512 examples at 8K, with both routers using the same model weights, raw horizon, and final link budget. Shifting the routing grid while holding the summary grid fixed offers a practical way to test for the same failure in other compressed attention designs.